\documentclass{opt2026} 

\usepackage{acronym}
\usepackage{booktabs}
\usepackage{enumitem}
\setlist{nosep}
\usepackage{multirow}
\usepackage{xcolor}
\usepackage{ragged2e}
\usepackage{dsfont}
\usepackage{tcolorbox}
\tcbuselibrary{breakable,skins}

\newtcolorbox{promptbox}[1]{
    colback=gray!5,     
    colframe=black!75,  
    fonttitle=\bfseries\small,
    title=#1,           
    arc=2mm,            
    boxrule=0.5pt,      
    left=5pt, right=5pt, top=5pt, bottom=5pt,
    fontupper=\small\ttfamily, 
    breakable           
}

\title[OOCO: Objective-Oriented Content Optimization]{OOCO: Objective-Oriented Content Optimization on Discrete Symbolic Manifolds}

\optauthor{%
\Name{Amirfarrokh Iranitalab}\thanks{Corresponding author.}, \Name{Emily Chen}, \Name{Yao Zhang}, \Name{Neil Kumar}, \Name{Swapnil Shinde}, \\ \Name{Pranab Mohanty}\\
\addr AI Foundations, Capital One, McLean, Virginia, United States\\
\small\texttt{\{amirfarrokh.iranitalab, emily.chen2, yao.zhang, neil.kumar,}\\
\small\texttt{ swapnil.shinde2, pranab.mohanty\}@capitalone.com}}

\newacro{NLG}{Natural Language Generation}
\newacro{OOCO}{Objective-Oriented Content Optimization}
\newacro{RLHF}{Reinforcement Learning from Human Feedback}
\newacro{CTG}{Controllable Text Generation}
\newacro{LLMs}{Large Language Models}
\newacro{GGES}{Gradient-Guided Empirical Search}

\begin{document}

\maketitle

\begin{abstract}%
We reframe controllable text revision as Objective-Oriented Content Optimization, a constrained stochastic optimization problem over a discrete sequence space. Given a source text and context, we maximize expected reader behavioral utility subject to semantic fidelity and perplexity constraints. To bypass non-differentiable token spaces, we compute directional derivatives of a surrogate objective function in continuous embedding space, decoupling gradient evaluation from sequence generation. We propose two gradient-guided search frameworks to map continuous ascent directions onto discrete transformation operators: Gradient-to-Strategy Mapping, which projects continuous derivatives via cosine alignment or a trained classifier, and Gradient-Guided Empirical Search, which scouts latent continuous trajectories to prune the operator space prior to local search. Evaluations on news virality and email engagement benchmarks demonstrate that gradient projection yields up to a 98.1 percent mean reward increase with competitive transfer to independent evaluators. Furthermore, hybrid trajectory scouting achieves competitive convergence while reducing empirical sample complexity by over thirtyfold compared to prompt-space optimization baselines.
\end{abstract}

\section{Introduction}
Traditional \ac{NLG} evaluates text via intrinsic fluency heuristics \cite{gatt2018survey,novikova2017why,hashimoto2019unifying}, which correlate weakly with real-world task effectiveness \cite{reiter2009investigation}. We reframe content rewriting as \ac{OOCO}: a constrained stochastic optimization problem where text quality is defined by an objective function or reward signal $R$ over a distribution of human behavioral responses $D$.

Rather than optimizing proxy metrics like BLEU \cite{papineni2002bleu} or ROUGE \cite{lin2004rouge}, we maximize the conditional expected reward $\mathbb{E}[R \mid x, u]$, where $x$ represents the source text and $u$ denotes user-specific contextual features. This formulation enables hyper-personalization by systematically traversing a high-dimensional rewriting strategy space to maximize behavioral impact while maintaining semantic invariance to preserve the original message.

Because the token search space is discrete and non-differentiable, continuous backpropagation cannot be applied directly to the text output. We address this by employing an LLM as a search operator guided by the gradient $\nabla R$ of a learned reward model \cite{zhou2023large}. To map continuous gradient vectors to discrete rewriting instructions, we evaluate two mechanisms: vector projection via cosine similarity in a strategy embedding space, and a multi-class "Interpreter Model" classifier \cite{belinkov2022probing}.

We empirically evaluate our framework on two objective-maximization benchmarks: digital virality optimization and hyper-personalized marketing email rewriting. The results demonstrate that our gradient-guided approach significantly increases the objective functions over standard baselines (achieving up to a 98.1\% reward increase) while satisfying semantic fidelity constraints ($\text{BES} \ge 0.880$) at over $30\times$ lower sample complexity.

\section{Related Work}

Traditional \ac{CTG} enforces attribute control via latent variable modeling under soft or hard constraints \cite{ficler2017controlling}. However, these approaches optimize internal sequence representations rather than external, non-linear reader response surfaces. Similarly, computational persuasion automates psychological levers \cite{cialdini2001influence} using static templates or categorical classifiers \cite{durmus2018exploring}. In contrast, our framework models text revision as data-driven optimization directly over an empirical reward function.

Generative personalization \cite{salemi2024lamp} leverages RLHF \cite{ouyang2022training} and DPO \cite{rafailov2024direct} to align model outputs with latent human preferences. Modern hyper-personalization relies on in-context retrieval \cite{salemi2024lamp, wu2023survey}, modular adapter tuning \cite{oppu2024democratizing}, or activation steering \cite{steerx2025disentangled}. While effective for stylistic replication and distribution matching, these techniques lack explicit mechanisms for scalar objective maximization under formal semantic boundaries. We differentiate our work by formalizing text generation as a constrained mathematical program that directly maximizes an external metric while treating semantic alignment and coherence as explicit optimization constraints.

\section{Methodology}
The \ac{OOCO} framework formulates text revision as a high-dimensional, constrained stochastic optimization problem over discrete sequence space to maximize an external behavioral reward signal.

\subsection{Problem Formulation and Challenges} \label{sec: problem-formulation}
Let $\mathcal{X}$ denote the discrete space of natural language sequences. Given a source sequence $x_0 \in \mathcal{X}$ and a contextual feature vector $u \in \mathbb{R}^k$ (e.g., user demographics for hyper-personalization), we formulate content optimization as the constrained mathematical program:
\begin{equation}
\begin{split}
    x^* = \arg\max_{x \in \mathcal{X}} \mathbb{E}_{y \sim P(D|x, u)} [f(y)] \\ 
    \text{subject to: } \mathcal{D}_{\text{sim}}(x, x_0) \leq \epsilon \text{ and } \mathcal{P}(x) \leq \tau
\end{split}
\label{optim-eq}
\end{equation}
where $y \sim P(D \mid x, u)$ is a stochastic reader behavioral response and $f(y)$ maps responses to a scalar utility. We approximate the intractable expectation via a differentiable surrogate reward model $\hat{R}_\phi(\mathbf{z}, u) \approx \mathbb{E}[f(y) \mid x, u]$, evaluated over latent text embeddings $\mathbf{z} = \text{Enc}(x) \in \mathbb{R}^d$. The terms $\mathcal{D}_{\text{sim}}$ and $\mathcal{P}$ define feasibility bounds for semantic distance and perplexity, respectively.

Direct optimization over $\mathcal{X}$ is ill-posed because the discrete sequence space $\mathcal{X}$ with cardinality $|V|^n$ is a non-differentiable symbolic domain that prevents direct auto-differentiation, while landscape discontinuities mean small token perturbations cause non-smooth phase shifts in readability and semantics, threatening constraint feasibility.

\subsection{Proposed Approaches} \label{subsec: proposed_approaches}

\begin{figure*}[h]
    \centering
    \includegraphics[width=0.99\textwidth]{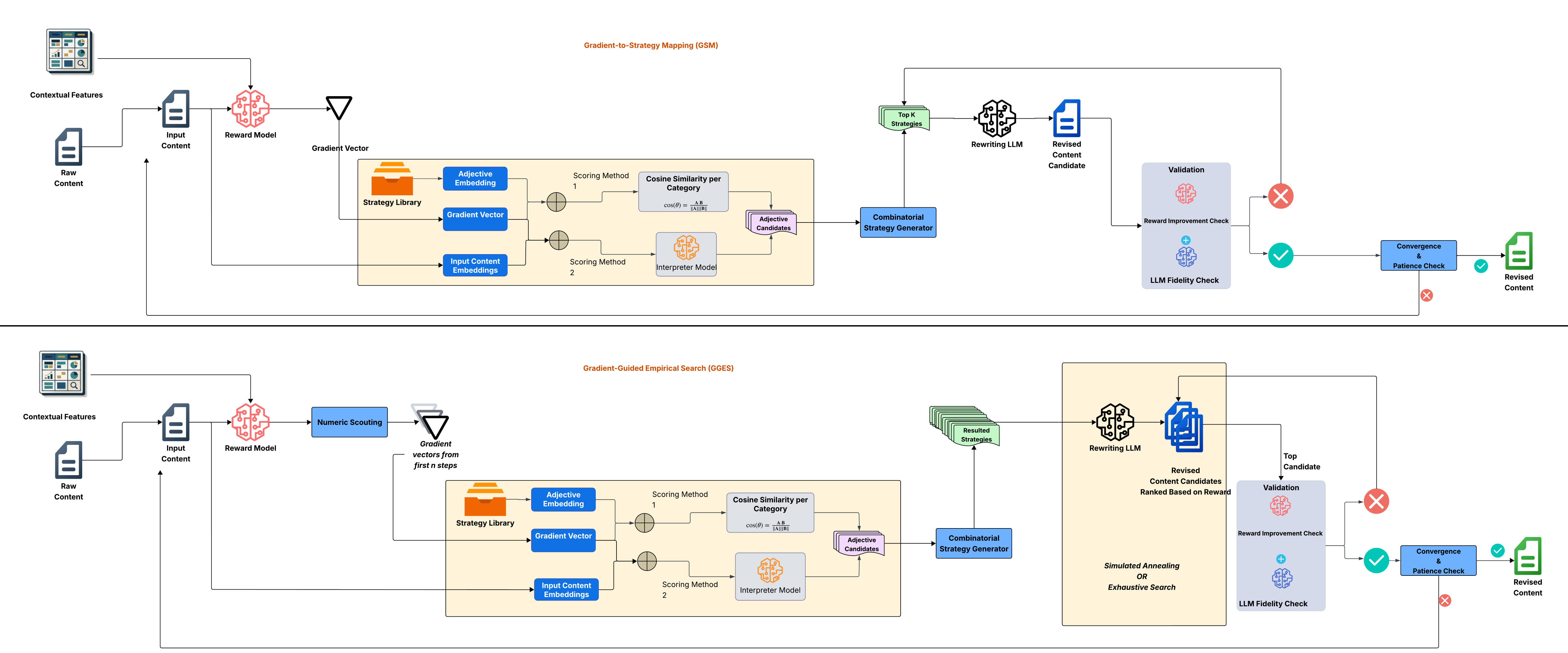}
    \caption{The Objective-Oriented Content Optimization (OOCO) architecture.}
    \label{fig:ucve_architecture}
\end{figure*}

To optimize over $\mathcal{X}$, we utilize a predefined library of rewriting strategies $\mathcal{S}$ comprising of $11^5 = 161,051$ combinatorial operators derived from 50 traits across 5 categories (allowing $0$ or $1$ of the $10$ traits per category; Appendix \ref{sec:appendix_strategy}). We decouple the gradient computation inside the continuous embedding space of the encoder from the discrete sequence generation executed by an LLM agent, eliminating the need for shared latent representations. Two approaches are proposed (Figure~\ref{fig:ucve_architecture}):

\subsubsection{Approach 1: Gradient-to-Strategy Mapping (GSM)}
GSM uses continuous ascent directions as local proposal heuristics for discrete operators. At iteration $t$, we compute the directional derivative of the surrogate model with respect to input embeddings, $\mathbf{g}^{(t)} = \nabla_{\mathbf{z}} \hat{R}_{\phi}(\mathbf{z}^{(t)}, u)$. This continuous vector is mapped to a discrete strategy $s^* \in \mathcal{S}$ via one of two projection functions:
\begin{enumerate}[leftmargin=1.2em, nosep]
    \item \textbf{Cosine Alignment:} Maximizing directional alignment with strategy embeddings $\mathbf{e}_s$:
    \begin{equation}
        s^* = \arg\max_{s \in \mathcal{S}} \text{cos-sim}(\nabla_{\mathbf{z}} \hat{R}_{\phi}, \mathbf{e}_s)
    \end{equation}
    \item \textbf{Interpreter Model:} Decoding $\mathbf{g}^{(t)}$ using a multi-class classifier trained on parallel stylistic vector shifts \cite{belinkov2022probing} (Appendix \ref{app:interpreter_model}).
\end{enumerate}
An LLM rewriting agent applies $s^*$ to generate candidate $x'$. A step is accepted if $\hat{R}_\phi(x') - \hat{R}_\phi(x^{(t)}) \ge \delta$ and semantic feasibility is verified. The step-by-step procedure for GSM is summarized in Figure~\ref{fig:ucve_architecture} and Appendix~\ref{sec:appendix_algorithms} (Algorithm~\ref{alg:gradient-to-strat}).

\subsubsection{Approach 2: Gradient-Guided Empirical Search (GGES)}
GGES uses a multi-phase continuous-discrete hybrid search:
\begin{enumerate}[leftmargin=1.2em, nosep]
    \item \textbf{Numerical Scouting:} Executes $n$ continuous gradient ascent steps in latent space: $\mathbf{z}^{(i+1)} = \mathbf{z}^{(i)} + \eta \nabla_{\mathbf{z}} \hat{R}_{\phi}(\mathbf{z}^{(i)}, u)$, collecting unconstrained trajectory gradients $\{\mathbf{g}^{(1)}, \dots, \mathbf{g}^{(n)}\}$.
    \item \textbf{Strategic Pruning \& Search:} Maps the gradient trajectory to constituent adjectives (through either Cosine Alignment or Interpreter Model from Approach 1) to prune $\mathcal{S}$ into a candidate sub-library $\mathcal{S}_{\text{cand}}$. If $|\mathcal{S}_{\text{cand}}| \le M$, we perform exhaustive evaluation; otherwise, we search $\mathcal{S}_{\text{cand}}$ via Simulated Annealing.
\end{enumerate}
The step-by-step procedure for GGES is detailed in Figure~\ref{fig:ucve_architecture} and Appendix~\ref{sec:appendix_algorithms} (Algorithm~\ref{alg:gges}).

\subsection{LLM Prompts and Optimization Constraints}
Feasibility boundaries $\mathcal{D}_{\text{sim}}(x, x_0) \le \epsilon$ and $\mathcal{P}(x) \le \tau$ are directly enforced via prompt instructions during LLM generation and verified post-rewrite using an LLM-as-a-Judge semantic audit (Appendix~\ref{prompts} includes all the LLM prompts).

\section{Experiments}
\label{sec:experiments}
We evaluate the OOCO optimization framework across two distinct problems to benchmark generalized content optimization and hyper-personalization.

\subsection{Experimental Setup}
\label{subsec:exp_setup}

Experiment I optimizes general audience appeal using the public Mashable News dataset \cite{Fernandes2015API} ($N=200$ test items), where the surrogate reward model $\hat{R}_{\phi}$ predicts binary article virality. Experiment II evaluates hyper-personalization on a proprietary marketing email corpus ($N=500$ test items), optimizing conditional click-through probability $\mathbb{E}[R \mid x, u]$ given user profile features $u$. Complete feature formulations and objective function architectures are detailed in Appendices \ref{sec:mash-features} and \ref{sec:email-features}.

We compare OOCO against two baselines: Best-of-$N$ Random Search (BNRS) being uniform random sampling of $N=20$ strategy permutations from library $\mathcal{S}$, selecting the candidate that maximizes $\hat{R}_{\phi}$, and an adaptation of ProTeGi \cite{pryzant2023automatic} to non-prompt content optimization.

Performance is evaluated via \textit{Optimization Metrics} (Mean Improvement \% and \% Improved, based on the objective functions, and "independent graders" which are XGBoost models trained using the same data and features) and audited against \textit{Constraint Satisfaction Metrics}: Bidirectional Entailment Score (BES) \cite{ahn2022evaluation, park2025efficient}, Length Ratio \cite{wu2025implementing, colombo2022infolm}, Perplexity \cite{kann2018sentence}, and Coherence \cite{graesser2004cohmetrix} (Table~\ref{tab:metrics}, Appendix~\ref{sec:appendix_eval_metrics} and Appendix~\ref{sec:metrics}) and \textit{Cost Metrics}: number of LLM calls per article, and total number of tokens used. To see a rewriting example, refer to Appendix \ref{sec:example}. Rewriting agents include Llama-3.3-70B-Instruct \cite{Dubeyetal2024Llama3} and GPT-OSS-120B \cite{openai2025gptoss} (see more in Appendix~\ref{sec:compute}). 

\subsection{Results and Analysis}

\begin{table*}[t]
\centering
\scriptsize
\setlength{\tabcolsep}{3pt}
\renewcommand{\arraystretch}{1.08}
\resizebox{\textwidth}{!}{%
\begin{tabular}{@{} l l c c c c c c c c c c @{}}
\toprule
  & & \multicolumn{2}{c}{\textbf{Reward Objective}} & \multicolumn{2}{c}{\textbf{Independent Grader}} & \multicolumn{4}{c}{\textbf{Constraint Satisfaction Metrics}} & \multicolumn{2}{c}{\textbf{Cost Metrics}} \\
\cmidrule(lr){3-4} \cmidrule(lr){5-6} \cmidrule(lr){7-10} \cmidrule(lr){11-12}
\textbf{Method} & \textbf{Model} & \textbf{Mean $\Delta$} & \textbf{\% Imp.} & \textbf{Mean $\Delta$} & \textbf{\% Imp.} & \textbf{BES $\uparrow$} & \textbf{Len. $\approx 1$} & \textbf{PPL $\downarrow$} & \textbf{Coh. $\uparrow$} & \textbf{Calls $\downarrow$} & \textbf{Tokens $\downarrow$} \\
\midrule
\multicolumn{12}{c}{\textbf{\textit{Experiment I: Mashable Content Optimization (Virality)}}} \\
\midrule
Baseline (BNRS) & Llama-3.3 & 13.25\% & 90.10\% & 1.30\% & 44.50\% & 0.859 & 0.850 & 0.362 & 0.381 & 20.0 & 5.2M \\
Baseline (BNRS) & gpt-oss-120b & 16.66\% & 91.10\% & 1.34\% & 37.84\% & 0.838 & 0.849 & 0.528 & 0.304 & 20.0 & \textbf{4.7M} \\
Baseline (ProTeGi) & Llama-3.3 & 14.09\% & 84.90\% & 1.49\% & 45.60\% & 0.862 & 0.884 & \textbf{0.277} & 0.373 & 182.9 & 53.0M \\
Baseline (ProTeGi) & gpt-oss-120b & \textbf{32.94\%} & 89.90\% & 1.72\% & 46.20\% & 0.705 & 0.869 & 0.370 & 0.335 & 538.6 & 193.2M \\
GSM-Cosine & Llama-3.3 & 7.77\% & 55.90\% & 3.72\% & 30.60\% & \textbf{0.963} & 0.926 & 0.489 & 0.357 & 66.6 & 23.0M \\
GSM-Cosine & gpt-oss-120b & 19.01\% & 68.80\% & 5.67\% & 38.10\% & 0.820 & 0.662 & 0.410 & 0.378 & 43.0 & 16.8M \\
GSM-Interpreter & Llama-3.3 & 7.29\% & 54.30\% & 3.92\% & 30.58\% & 0.950 & \textbf{0.953} & 0.627 & 0.365 & 66.3 & 24.0M \\
GSM-Interpreter & gpt-oss-120b & 18.80\% & 69.00\% & 5.48\% & 38.80\% & 0.704 & 0.653 & 0.531 & 0.400 & 47.5 & 18.4M \\
GGES-Cosine & Llama-3.3 & 12.75\% & 81.60\% & 5.48\% & 43.90\% & 0.883 & 0.896 & 0.587 & 0.388 & 193.9 & 68.1M \\
GGES-Cosine & gpt-oss-120b & 31.12\% & \textbf{93.90\%} & \textbf{7.35\%} & \textbf{48.26\%} & 0.631 & 0.449 & 0.477 & \textbf{0.463} & 199.4 & 72.0M \\
GGES-Interpreter & Llama-3.3 & 6.23\% & 68.80\% & 4.42\% & 36.20\% & 0.954 & 0.930 & 0.612 & 0.391 & \textbf{13.0} & 4.7M \\
GGES-Interpreter & gpt-oss-120b & 13.86\% & 76.90\% & 5.57\% & 41.30\% & 0.744 & 0.683 & 0.505 & 0.389 & 15.9 & 6.3M \\
\midrule
\multicolumn{12}{c}{\textbf{\textit{Experiment II: Marketing Email Hyper-Personalization (Click-Through)}}} \\
\midrule
Baseline (BNRS) & Llama-3.3 & 48.1\% & \textbf{95.1\%} & 35.5\% & \textbf{79.0\%} & 0.942 & 0.777 & 0.480 & 0.394 & 41.0 & 6.0M \\
Baseline (BNRS) & gpt-oss-120b & 60.3\% & 89.8\% & 33.4\% & 71.1\% & 0.926 & 0.925 & 0.505 & 0.365 & 41.0 & 12.9M \\
Baseline (ProTeGi) & Llama-3.3 & 61.7\% & 91.0\% & \textbf{43.6\%} & 78.7\% & 0.681 & 0.901 & 0.497 & 0.440 & 134.5 & 17.3M \\
Baseline (ProTeGi) & gpt-oss-120b & 43.6\% & 73.8\% & 32.3\% & 64.9\% & 0.905 & 0.928 & \textbf{0.450} & 0.401 & 238.7 & 65.9M \\
GSM-Cosine & Llama-3.3 & 33.2\% & 84.5\% & 22.9\% & 65.8\% & 0.944 & 0.809 & 0.505 & 0.414 & 77.6 & 13.9M \\
GSM-Cosine & gpt-oss-120b & 97.5\% & 89.9\% & 39.7\% & 70.9\% & 0.886 & \textbf{0.931} & 0.530 & 0.353 & 106.4 & 44.5M \\
GSM-Interpreter & Llama-3.3 & 33.6\% & 84.8\% & 23.6\% & 66.9\% & 0.947 & 0.807 & 0.504 & 0.416 & 77.7 & 13.9M \\
GSM-Interpreter & gpt-oss-120b & \textbf{98.1\%} & 90.3\% & 40.2\% & 71.5\% & 0.880 & 0.930 & 0.517 & 0.354 & 107.9 & 45.1M \\
GGES-Cosine & Llama-3.3 & 29.8\% & 86.2\% & 19.8\% & 62.0\% & 0.929 & 0.837 & 0.508 & 0.413 & 47.5 & 9.3M \\
GGES-Cosine & gpt-oss-120b & 67.0\% & 74.4\% & 37.4\% & 57.1\% & 0.681 & 0.662 & 0.556 & 0.493 & 71.7 & 25.2M \\
GGES-Interpreter & Llama-3.3 & 15.9\% & 76.3\% & 7.5\% & 35.5\% & \textbf{0.968} & 0.910 & 0.495 & 0.466 & \textbf{11.9} & \textbf{2.3M} \\
GGES-Interpreter & gpt-oss-120b & 66.1\% & 74.3\% & 37.8\% & 62.1\% & 0.747 & 0.712 & 0.546 & \textbf{0.562} & 15.9 & 5.7M \\
\bottomrule
\end{tabular}%
}
\caption{Full-scale experimental evaluation comparing OOCO frameworks against the baseline.}
\label{tab:full_scale_experiments}
\end{table*}

Table~\ref{tab:full_scale_experiments} summarizes results across both experiments, averaged over five independent runs (standard deviations are omitted due to negligible variance). On the email surface, GSM-Interpreter (GPT-120B) maximizes the surrogate objective $\hat{R}_\phi$ with a $98.1\%$ mean reward increase ($90.3\%$ coverage), outperforming the baselines (BNRS, $60.3\%$ and ProTeGi, $43.6\%$). On the Mashable landscape, GGES-Cosine achieves $\Delta \hat{R}_\phi = 31.12\%$ ($93.9\%$ coverage), matching ProTeGi ($32.94\%$) while bypassing high-dimensional prompt search instability.

Evaluating candidates on an independent evaluator $R_{\text{ind}}$ quantifies resistance to surrogate overfitting. On Mashable, OOCO retains $\Delta R_{\text{ind}} \in [3.72\%, 7.35\%]$ compared to baselines ($1.30\%\text{--}1.72\%$), indicating up to $4.3\times$ higher generalization. On email, GSM-Interpreter transfers 40.2\% mean gain to $R_{\text{ind}}$---approaching ProTeGi's peak transfer (43.6\%) while using less than half the API calls (107.9 vs.\ 238.7) and maintaining tighter semantic alignment.

Optimization trajectories reveal a Pareto trade-off between reward gain and constraint satisfaction. Cosine projection targets objective peaks ($31.12\%$ gain) at the cost of semantic drift ($\text{BES}=0.631$), whereas Interpreter guidance maintains high fidelity ($\text{BES} \ge 0.880$, $L_r \approx 0.930$). Crucially, GGES-Interpreter converges in $11.9\text{--}15.9$ calls ($2.3\text{M}\text{--}6.3\text{M}$ tokens) compared to ProTeGi's $538.6$ calls ($193.2\text{M}$ tokens)---a $34\times$ reduction in sample complexity.

\section{Discussion, Limitations, and Broader Impact}
The empirical results demonstrate that embedding-space gradient projection effectively navigates non-differentiable sequence manifolds. While prompt-space baselines (ProTeGi) suffer sample complexity ($>500$ calls), continuous-discrete hybrid scouting (GGES-Interpreter) achieves competitive convergence within $11.9\text{--}15.9$ calls ($>30\times$ sample reduction). Crucially, results reveal a clear Pareto frontier between reward gain and quality preservation: Cosine-aligned variants aggressively target objective peaks at the expense of fluency, whereas Interpreter guidance regularizes trajectories---maintaining strict semantic equivalence ($\text{BES} \ge 0.880$). Moreover, $40.2\%$ transfer to an independent evaluator ($R_{\text{ind}}$) confirms OOCO captures generalized engagement rather than exploiting surrogate model noise, though ProTeGi slightly edges peak email transfer ($43.6\%$) due to expected surrogate overfitting.

Several limitations and societal considerations persist. Algorithmic performance relies on the fidelity of differentiable surrogate reward models $\hat{R}_\phi$; validating whether offline gains translate to true distribution shifts requires live A/B testing. Additionally, feasibility boundaries are currently maintained via prompt instructions and post-hoc audits rather than hard mathematical projections (e.g., Lagrangian multipliers). Finally, aligning sequence generation with scalar objectives poses dual-use risks if paired with malicious targets (e.g., maximizing disinformation), necessitating strict semantic invariance constraints and rigorous governance in deployed settings.

\bibliography{custom}

\newpage
\appendix
\section{Strategy Library Taxonomy}
\label{sec:appendix_strategy}

The full taxonomy of the rewriting strategy library is provided in Table \ref{tab:strategy_library}

\begin{table*}[htbp]
\centering
\scriptsize
\setlength{\tabcolsep}{4pt}
\renewcommand{\arraystretch}{0.90}

\begin{tabular}{@{} p{2.1cm} p{2.5cm} p{\dimexpr\textwidth-2.1cm-2.5cm-6\tabcolsep} @{}}
\toprule
\textbf{Category} & \textbf{Adjective} & \textbf{Operational Definition / Style Guide} \\
\midrule
\multirow{10}{=}{\textbf{The ``Vibe'' \& Tone}} 
 & Bold & Use strong, confident statements; strictly avoid hedging. \\
 & Playful & Adopt a lighthearted, witty tone with conversational phrasing. \\
 & Subtle & Deliver messages with nuance, restraint, and understated styling. \\
 & Clinical & Use objective, detached, factual language free of emotional bias. \\
 & Formal & Use elevated, professional, and grammatically strict language. \\
 & Authoritative & Write with commanding expertise as a definitive source of truth. \\
 & Visceral & Use vivid, emotionally charged, and sensory-rich language. \\
 & Intellectual & Elevate prose with academic phrasing and rich vocabulary. \\
 & Warm & Use an inviting, empathetic, and friendly conversational tone. \\
 & Dry & Deliver matter-of-fact, understated statements with deadpan humor. \\
\midrule
\multirow{10}{=}{\textbf{Clarity \& Precision}} 
 & Lucid & Ensure text is highly transparent, clear, and instantly understandable. \\
 & Precise & Use exact terminology and concrete details to eliminate all ambiguity. \\
 & Granular & Focus heavily on minute details and highly specific elements. \\
 & Holistic & Highlight the big-picture view, connecting details to overarching themes. \\
 & Concise & Deliver ideas briefly and directly; eliminate unnecessary filler words. \\
 & Direct & Address main points head-on without circumlocution. \\
 & Oblique & Approach topics indirectly through implication and subtle suggestion. \\
 & Accessible & Frame concepts simply so a layperson can easily comprehend. \\
 & Esoteric & Use highly specialized, domain-specific terminology for niche audiences. \\
 & Cryptic & Use enigmatic, open-ended statements that leave room for interpretation. \\
\midrule
\multirow{10}{=}{\textbf{Structure \& Flow}} 
 & Dynamic & Vary sentence length and structure to create an energetic pace. \\
 & Methodical & Build arguments systematically through a logical, step-by-step structure. \\
 & Linear & Maintain strict chronological or logical progression without digressions. \\
 & Erratic & Use rapid, unexpected transitions between ideas to create disjointed flow. \\
 & Cohesive & Ensure sentences are tightly integrated and transition seamlessly. \\
 & Staccato & Employ short, punchy, and abrupt sentences for dramatic emphasis. \\
 & Balanced & Maintain a steady rhythm with symmetric clauses and balanced arguments. \\
 & Organic & Allow ideas to flow naturally, resembling an intuitive train of thought. \\
 & Static & Maintain a highly uniform, predictable sentence structure and pace. \\
 & Circular & Begin and end on the same concept, looping back to the main premise. \\
\midrule
\multirow{10}{=}{\textbf{Complexity \& Depth}} 
 & Dense & Maximize information density by packing meaning into minimal space. \\
 & Minimalist & Use the absolute bare minimum of words to convey core concepts. \\
 & Nuanced & Capture subtle distinctions, complex gray areas, and multi-faceted views. \\
 & Simple & Keep explanations straightforward and use common, everyday vocabulary. \\
 & Lean & Strip away auxiliary adverbs and adjectives for efficient, muscular prose. \\
 & Rich & Use elaborate, highly descriptive, and evocative phrasing. \\
 & Abstract & Focus on theoretical, conceptual ideas rather than concrete realities. \\
 & Concrete & Anchor arguments in tangible, physical examples and real-world realities. \\
 & Layered & Embed multiple subtexts and interpretative layers within the text. \\
 & Shallow & Maintain focus strictly on the surface level; avoid deep implications. \\
\midrule
\multirow{10}{=}{\textbf{Innovation \& Execution}} 
 & Radical & Present arguments in a groundbreaking, paradigm-shifting manner. \\
 & Traditional & Adhere strictly to classical styling, established standards, and norms. \\
 & Polished & Produce highly refined, smooth, and meticulously edited prose. \\
 & Raw & Maintain an unrefined, authentic, and emotionally unfiltered language. \\
 & Spontaneous & Give the text an energetic, improvised, and highly natural feel. \\
 & Systematic & Organize concepts into rigid, structured, and repeatable frameworks. \\
 & Fresh & Use novel phrasing and modern metaphors; strictly avoid clichés. \\
 & Elegant & Construct graceful, sophisticated sentences that flow effortlessly. \\
 & Functional & Prioritize practical utility and functional clarity over artistic style. \\
 & Disciplined & Exercise strict control over the scope; avoid any stylistic excesses. \\
\bottomrule
\end{tabular}
\caption{The taxonomy of the rewriting strategy library ($|\mathcal{S}|=11^5 = 161,051$). Composite strategies are parameterized by selecting $0$ or $1$ trait from each of the $5$ categories containing $10$ adjectives each $((10+1)^5)$, constructed over a $50$-trait atomic basis.}
\label{tab:strategy_library}
\end{table*}

\section{Interpreter Model: Architecture and Training Details}
\label{app:interpreter_model}

The Interpreter Model parameterizes a continuous-to-discrete mapping function $g_\theta: \mathbb{R}^{2d} \to [0,1]^{|\mathcal{S}|}$ that decodes local embedding perturbations $\Delta\mathbf{E}$—conditioned on a base text embedding $\mathbf{E}_{\text{base}}$—into a probability distribution over discrete rhetorical operators in $\mathcal{S}$. This section outlines the dataset construction, synthetic gradient trajectory generation, and neural architectural parameters.

\subsection{Data Collection and Length-Stratified Sampling}
\label{app:sub:interpreter_data}

To ensure the classifier learns pure directional vector transformations rather than uninformative sequence-length artifacts, base texts $T_{\text{base}}$ were aggregated across diverse linguistic manifolds: conversational dialogue (\texttt{everyday\_language}), technical news (\texttt{20\_newsgroups}), formal encyclopedic prose (\texttt{wikitext-2}), and narrative fiction (\texttt{pastel\_train}, \texttt{pastel\_paragraph}). 

We applied length-stratified sampling across six word-count partitions ($15\text{--}50$, $51\text{--}100$, $101\text{--}200$, $201\text{--}300$, $301\text{--}400$, and $>400$ words). Sampling 2,000 instances per major partition (and 1,000 for the smallest) yielded $N = 11,000$ base sequences ($T_{\text{base}}$). This controls for scale-dependent embedding norm variations during gradient decoding.

\subsection{Learning Strategic Instructions via Synthetic Data}
\label{app:sub:interpreter_synthetic}

To train the classifier over the full combinatorial strategy domain, we generated a parallel corpus of original ($T_{\text{base}}$) and stylistically perturbed texts ($T_{\text{syn}}$) using an LLM conditioned on semantic preservation prompts (Appendix~\ref{prompts}).

\paragraph{Phase A (Orthogonal Transformations):} Generated 100,000 synthetic rewrites by applying isolated single-adjective operators from the 50-element pool in $\mathcal{S}$ (2,000 instances per trait) to establish primary directional basis vectors.
    
\paragraph{Phase B (Combinatorial Mixtures):} Generated 425,000 synthetic rewrites conditioned on multi-trait composite strategies (2 to 5 active category traits) to model non-linear interactions across rhetorical dimensions.

The resulting 525,000 parallel pairs were encoded using \texttt{all-mpnet-base-v2} ($d=768$). Isolating directional displacement via $\Delta\mathbf{E} = \mathbf{E}_{\text{syn}} - \mathbf{E}_{\text{base}}$ yields the training mapping dataset $D_{\text{interpreter}} = \{([\mathbf{E}_{\text{base}} \oplus \Delta\mathbf{E}], \mathbf{y}_i)\}_{i=1}^{525,000}$, where $\mathbf{y}_i \in \{0,1\}^{50}$ is the multi-hot indicator vector of applied strategies.

\subsection{Interpreter Architecture and Context-Aware Translation}
\label{app:sub:interpreter_architecture}

The Interpreter Model is structured as a Base-Conditioned Feedforward Network. Concatenating the base vector $\mathbf{E}_{\text{base}}$ with the perturbation vector $\Delta\mathbf{E}$ forms a 1536-dimensional state vector $\mathbf{x}$, providing explicit contextual conditioning. Formally, the forward pass is defined as:

\begin{equation}
\begin{aligned}
    \mathbf{x} &= [\mathbf{E}_{\text{base}} \oplus \Delta\mathbf{E}] \in \mathbb{R}^{1536} \\
    \mathbf{h}_1 &= \text{Dropout}(\text{ReLU}(\text{BN}(\mathbf{W}_1 \mathbf{x} + \mathbf{b}_1))) \\
    \mathbf{h}_2 &= \text{Dropout}(\text{ReLU}(\text{BN}(\mathbf{W}_2 \mathbf{h}_1 + \mathbf{b}_2))) \\
    \mathbf{\hat{y}} &= \mathbf{W}_3 \mathbf{h}_2 + \mathbf{b}_3
\end{aligned}
\end{equation}

where $\mathbf{W}_1 \in \mathbb{R}^{512 \times 1536}$, $\mathbf{W}_2 \in \mathbb{R}^{256 \times 512}$, and $\mathbf{W}_3 \in \mathbb{R}^{50 \times 256}$ represent learnable weight matrices, $\text{BN}$ denotes 1D Batch Normalization, and dropout probability is set to $p=0.2$. Output logits $\mathbf{\hat{y}} \in \mathbb{R}^{50}$ parameterize the predicted probabilities across the 50 strategy traits.

\begin{figure}[h]
    \centering
    \includegraphics[scale=0.25]{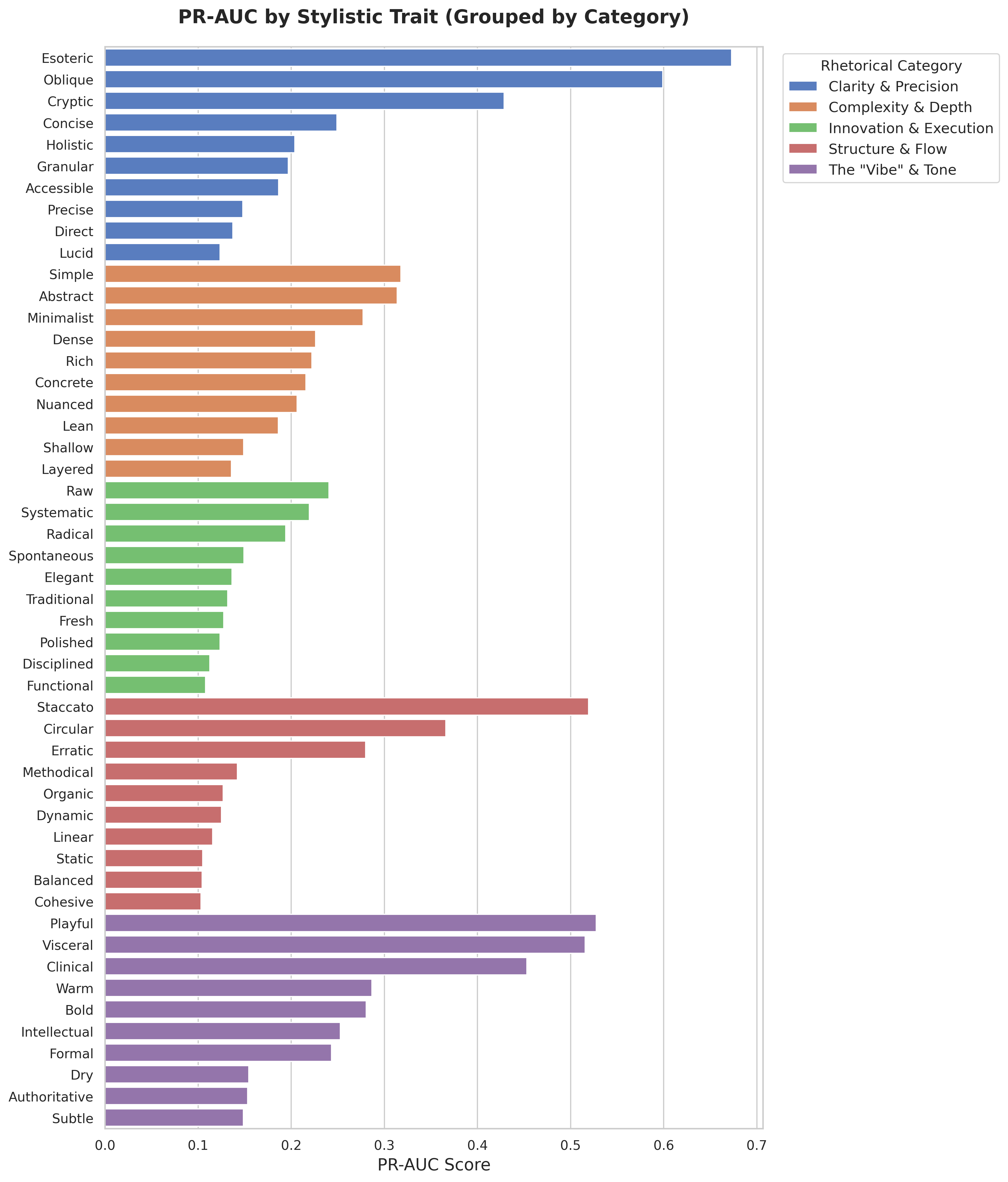}
    \caption{Precision-Recall AUC across 50 rhetorical traits evaluated on the held-out test split. The model accurately decodes directional vector shifts ($[\mathbf{E}_{\text{base}} \oplus \Delta\mathbf{E}]$) into discrete strategy targets, with higher performance on geometrically distinct rhetorical operators.}
    \label{fig:interpreter_results}
\end{figure}

The dataset $D_{\text{interpreter}}$ was evaluated on an 80/10/10 train/validation/test split. Test-set evaluation (Figure \ref{fig:interpreter_results}) confirms high classification accuracy, with performance variations reflecting the intrinsic geometric separation of individual rhetorical traits in embedding space.

\section{Algorithms}
\label{sec:appendix_algorithms}
The algorithms of the two proposed approaches (see Section~\ref{subsec: proposed_approaches}) are presented in this section (Algorithm~\ref{alg:gradient-to-strat} and Algorithm~\ref{alg:gges}). 

\begin{algorithm2e}[h]
\caption{Gradient-to-Strategy Mapping (GSM)}
\label{alg:gradient-to-strat}
\SetAlgoLined
\DontPrintSemicolon
\small 

\KwData{Source $x_0$, Context $u$, Reward $\hat{R}_{\phi}$, Threshold $\delta$, Limits $k, T, P$}
\KwResult{Optimized sequence $x^*$}

$x^{(0)} \leftarrow x_0$, $x^* \leftarrow x_0$, $R^* \leftarrow -\infty$, $p \leftarrow 0$\;

\For{$t = 0$ \KwTo $T-1$}{
    Compute $\mathbf{z}^{(t)} \leftarrow \text{\normalfont Enc}(x^{(t)})$ and $\mathbf{g}^{(t)} \leftarrow \nabla_{\mathbf{z}} \hat{R}_{\phi}(\mathbf{z}^{(t)}, u)$\;
    Retrieve top-$k$ strategies $\{s_1, \dots, s_k\} \subset \mathcal{S}$ via Cosine or Interpreter\;
    $x^{(t+1)} \leftarrow x^{(t)}$\;

    \For{strategy $s_i \in \{s_1, \dots, s_k\}$}{
        Sample candidate $x'$ via LLM rewrite conditioned on $x^{(t)}$ and $s_i$\;
        \If{$\hat{R}_{\phi}(x') - \hat{R}_{\phi}(x^{(t)}) \ge \delta$ \textbf{\textnormal{and}} $x'$ \textnormal{is valid}}{
            $x^{(t+1)} \leftarrow x'$\;
            \textbf{break}\;
        }
    }

    \eIf{$x^{(t+1)} \neq x^{(t)}$}{
        \If{$\hat{R}_{\phi}(x^{(t+1)}) > R^*$}{
            $x^* \leftarrow x^{(t+1)}$, $R^* \leftarrow \hat{R}_{\phi}(x^{(t+1)})$, $p \leftarrow 0$\;
        }
    }{
        $p \leftarrow p + 1$\;
        \If{$p \ge P$}{\textbf{break}\;}
    }
}
\Return{$x^*$}
\end{algorithm2e}

\begin{algorithm2e}[h]
\caption{Gradient-Guided Empirical Search (GGES)}
\label{alg:gges}
\SetAlgoLined
\DontPrintSemicolon
\small 

\KwData{Source $x_0$, Context $u$, Reward $\hat{R}_{\phi}$, Threshold $\delta$, Limits $M, T, P$}
\KwResult{Optimized sequence $x^*$}

$x^{(0)} \leftarrow x_0$, $x^* \leftarrow x_0$, $R^* \leftarrow \hat{R}_{\phi}(x_0, u)$, $p \leftarrow 0$\;

\For{$t = 0$ \KwTo $T-1$}{
    
    Latent ascent $\mathbf{z}^{(i+1)} \leftarrow \mathbf{z}^{(i)} + \eta \nabla_{\mathbf{z}} \hat{R}_{\phi}(\mathbf{z}^{(i)}, u) \implies$ gradients $\{\mathbf{g}^{(1..n)}\}$\;
    Map $\{\mathbf{g}^{(i)}\}$ to library $\mathcal{S}$ to form candidate set $\mathcal{S}_{\text{cand}}$\;

    Rank $\mathcal{S}_{\text{cand}}$ via Exhaustive Search (if $|\mathcal{S}_{\text{cand}}| \le M$) or SA\;
    $x^{(t+1)} \leftarrow x^{(t)}$\;

    \For{candidate $x' \in \text{\normalfont Ranked}(\mathcal{S}_{\text{cand}})$}{
        \If{$\hat{R}_{\phi}(x') - \hat{R}_{\phi}(x^{(t)}) \ge \delta$ \textbf{\textnormal{and}} $x'$ \textnormal{is valid}}{
            $x^{(t+1)} \leftarrow x'$\;
            \textbf{break}\;
        }
    }

    \eIf{$x^{(t+1)} \neq x^{(t)}$}{
        \If{$\hat{R}_{\phi}(x^{(t+1)}) > R^*$}{
            $x^* \leftarrow x^{(t+1)}$, $R^* \leftarrow \hat{R}_{\phi}(x^{(t+1)})$, $p \leftarrow 0$\;
        }
    }{
        $p \leftarrow p + 1$\;
        \If{$p \ge P$}{\textbf{break}\;}
    }
}
\Return{$x^*$}
\end{algorithm2e}

\clearpage
\section{Prompt Templates}
\label{prompts}

\begin{promptbox}{Prompt Template for Generating 'KEY POINTS FROM ORIGINAL ARTICLE'}
\label{tab:summarization_prompt}
Summarize the following article as a bullet-point list of key facts, claims, and themes. Capture every important detail — this summary will be used to verify that future rewrites preserve the original meaning. \\
\\
\textbf{ARTICLE:} \\
\texttt{\{article\_text\}} \\
\\
Provide ONLY the bullet-point summary, no introductory or concluding remarks.
\end{promptbox}

\begin{promptbox}{Prompt Template for Iterative Content Rewriting}
\label{tab:iterative_rewriting_prompt}
The following bullet points summarize the key facts, claims, and themes of the original article. Your rewrite MUST preserve ALL of these points — do not drop, contradict, or fabricate any of them. \\
\\
\textbf{KEY POINTS FROM ORIGINAL ARTICLE:} \\
\texttt{\{bullet\_summary\}} \\
\\
\textbf{ORIGINAL WORD COUNT:} \texttt{\{original\_word\_count\}} \\
\\
--- \\
\\
Rewrite the following text to make it more engaging based on the STYLE GUIDANCE while strictly adhering to the original meaning. \\
\\
\textbf{TEXT TO REWRITE:} \\
\texttt{\{current\_text\}} \\
\\
\textbf{STYLE GUIDANCE:} \\
\texttt{\{\% for cat, adj, desc in selected\_items -\%\}} \\
- \texttt{\{cat\}} (\texttt{\{adj\}}): \texttt{\{desc\}} \\
\texttt{\{\% endfor \%\}} \\
\\
\textbf{RULES:} \\
- \textbf{Maintain Fidelity:} Do not invent new details that the original author wouldn't recognize. \\
- \textbf{Surgical Improvements:} Only change words or sentence structures that directly benefit from the Style Guidance. If a sentence is already effective, leave it alone. \\
- \textbf{Constraint over Creativity:} The core facts and topic are non-negotiable. Do not add details that weren't in the source. \\
- \textbf{Length:} Stay within $\pm20\%$ of the original word count (\texttt{\{original\_word\_count\}} words). Your rewrite should be between \texttt{\{min\_words\}} and \texttt{\{max\_words\}} words. Keep the same number of paragraphs plus/minus 1 as the original text. \\
- \textbf{Natural Clarity:} The text must be easy for a human to read on the first pass. Avoid overcomplicated sentence structures or dense phrasing. If a rewrite sounds like "word salad" or gibberish, discard it and try a simpler approach. \\
- \textbf{Output:} Provide ONLY the rewritten text without any introductory or concluding remarks. \\
\\
\textbf{IMPORTANT CORRECTION:} A previous rewrite of this text was rejected because it drifted from the original meaning. The specific issue was: \\
\texttt{\{fidelity\_feedback\}} \\
\\
You MUST avoid this problem. Apply the stylistic changes above while strictly preserving the original facts, claims, and meaning. Do not introduce any new information or change the subject matter.
\end{promptbox}

\begin{promptbox}{Prompt Template for Semantic Fidelity Check}
\label{tab:fact_check_prompt}
You are a fact-checking editor. Compare the ORIGINAL and REWRITTEN texts below. \\
\\
\textbf{ORIGINAL:} \\
\texttt{\{original\_text\}} \\
\\
\textbf{REWRITTEN:} \\
\texttt{\{rewritten\_text\}} \\
\\
Does the rewritten text preserve the same core facts, claims, and overall meaning as the original? Minor stylistic changes are acceptable, but the rewrite must NOT: \\
- Add new facts or claims not in the original \\
- Remove or contradict any key information \\
- Change the topic or subject matter \\
- Significantly alter the meaning of any statement \\
- Have overcomplicated sentence structures or dense phrasing \\
- Sound like "word salad" or gibberish \\
\\
Answer with ONLY "PASS" or "FAIL" on the first line, followed by a one-sentence explanation.
\end{promptbox}

\begin{promptbox}{Prompt Template for Unified Baseline Benchmark}
\label{tab:baseline_prompts}
\textnormal{\textit{[Objective for Mashable Virality Environment:]}} \\
Rewrite the following text to maximize its virality and broad audience appeal, while strictly adhering to the original meaning. \\
\\
\textnormal{\textit{[Objective for Email Engagement Environment:]}} \\
Rewrite the following text to make it more engaging and personalized to the provided recipient profile, while strictly adhering to the original meaning. \\
\\
\textnormal{\textit{[Injected for Email Engagement Environment Only]}} \\
\textbf{TARGET PROFILE:} \\
To help you tailor the tone, urgency, and complexity, here is the profile compared to the average population (Mean $\pm$ Standard Deviation): \\
\texttt{\{context\_str\}} \\
\\
\textnormal{\textit{[Injected for Random Search Baseline Only]}} \\
\textbf{STYLE GUIDANCE:} \\
You must flawlessly adopt the following stylistic attributes in your rewrite: \\
\texttt{\{style\_instructions\}} \\
\\
\textbf{TEXT TO REWRITE:} \\
\texttt{\{current\_text\}} \\
\\
\textbf{RULES:} \\
- \textbf{Maintain Fidelity:} Do not invent new details that the original author wouldn't recognize. \\
- \textbf{Surgical Improvements:} Only change words or sentence structures that directly adapt the text to the optimization goal [and Style Guidance]. If a sentence is already effective, leave it alone. \\
- \textbf{Constraint over Creativity:} The core facts and topic are non-negotiable. Do not add details, product offers, or features that weren't in the source. \\
- \textbf{Length:} Stay within $\pm20\%$ of the original word count (\texttt{\{original\_word\_count\}} words). Your rewrite should be between \texttt{\{min\_words\}} and \texttt{\{max\_words\}} words. Keep the same number of paragraphs plus/minus 1 as the original text. \\
- \textbf{Natural Clarity:} The text must be easy for a human to read on the first pass. Avoid overcomplicated sentence structures or dense phrasing. \\
- \textbf{Output:} Provide ONLY the rewritten text without any introductory or concluding remarks.
\end{promptbox}

\begin{promptbox}{Prompt Template for Synthetic Generation}
\label{tab:synthetic_prompt_template}
Rewrite the following source by adopting the specific stylistic traits listed below. Make only targeted improvements --- do not change the topic, facts, or overall structure: \\                                  
\texttt{\{style\_guidelines\}} \\                                   \\                                                                
\textbf{\#\# Guidelines to follow:} \\
1. Ensure the core content, facts, and original meaning of the source remain completely unaltered. \\                              
2. The length of the new text should be roughly the same as the original. \\                                                        
3. The structure of individual parts (such as line spacing, bullet points) must remain intact. \\                               
4. Do not omit, add, or hallucinate any core information. Your goal is to purely change the stylistic presentation according to the traits above. \\
5. Output ONLY the rewritten text. \\                    
Source: \{text\}
\end{promptbox}

\section{Mashable News Virality Data and Model} 
\label{sec:mash-features}

\subsection{Dataset \& Normalization}
The generalized virality optimization environment is parameterized on $N=18,347$ processed instances sampled from the UCI Machine Learning Repository \cite{Fernandes2015API} ($70:30$ train/test split). To stabilize the right-skewed raw share distribution $s_i$, we construct a normalized scalar reward target $\hat{s}_i \in [0, 1]$ via geometric mean normalization:
\begin{equation}
    \hat{s}_i = \log\left(1 + \sqrt{\frac{s_i}{\text{kw\_avg}_i \times \text{reference\_shares}_i}}\right)
\end{equation}
This removes topic- and author-level baseline variance. Thresholding at $\hat{s}_i \ge 0.5$ defines a binary virality indicator $y \in \{0, 1\}$.

\subsection{Feature Space \& Objective Function}
The surrogate objective function $R(\mathbf{x}, \mathbf{z})$ ingests a $783$-dimensional concatenated feature vector $\mathbf{v} = [\mathbf{x} \parallel \mathbf{z}] \in \mathbb{R}^{783}$, combining a $768$-dimensional dense text embedding $\mathbf{x} = \text{Enc}(x)$ (\texttt{all-mpnet-base-v2} \cite{reimers-2019-sentence-bert, song2020mpnet}) and a fixed $15$-dimensional metadata vector $\mathbf{z} \in \mathbb{R}^{15}$ (Table \ref{tab:single_col_features}).

The objective function is parameterized as a shallow Multi-Layer Perceptron (MLP):
\begin{equation}
\begin{aligned}
    \mathbf{v} &= [\mathbf{x} \parallel \mathbf{z}] \in \mathbb{R}^{783} \\
    \mathbf{h}_1 &= \text{Dropout}_{0.3}(\text{ReLU}(\text{BN}(\mathbf{W}_1 \mathbf{v} + \mathbf{b}_1))) \\
    \mathbf{h}_2 &= \text{Dropout}_{0.3}(\text{ReLU}(\text{BN}(\mathbf{W}_2 \mathbf{h}_1 + \mathbf{b}_2))) \\
    \hat{p} &= \sigma(\mathbf{W}_3 \mathbf{h}_2 + \mathbf{b}_3)
\end{aligned}
\end{equation}
where $\mathbf{W}_1 \in \mathbb{R}^{256 \times 783}$, $\mathbf{W}_2 \in \mathbb{R}^{64 \times 256}$, $\mathbf{W}_3 \in \mathbb{R}^{1 \times 64}$, and $\hat{p} \in (0,1)$ estimates virality probability. Restricting the architecture to two hidden layers yields a smooth, well-conditioned gradient surface $\nabla_{\mathbf{x}} R$, preventing landscape discontinuities during optimization. The model is trained using Binary Cross-Entropy loss ($lr = 10^{-3}$, weight decay $= 10^{-3}$, batch size $256$, test ROC-AUC $= 0.784$).

\begin{table}[h]
\centering
\footnotesize 
\setlength{\tabcolsep}{3pt} 

\begin{tabular}{@{} p{0.28\columnwidth} p{0.37\columnwidth} p{0.31\columnwidth} @{}}
\toprule
\textbf{Feature} & \textbf{Description} & \textbf{Rationale} \\ 
\midrule
\texttt{kw\_avg\_avg} & Mean shares: articles with same best keywords. & Proxy for topic-level distribution potential. \\ \addlinespace
\texttt{self\_ref\_avg} & Mean shares of referenced articles. & Controls for outlet/author baseline audience. \\ \addlinespace
\texttt{kw\_avg\_max} & Mean of max shares among keyword groups. & Upper bound of topic reach. \\ \addlinespace
\texttt{kw\_max\_avg} & Max keyword group's avg. shares. & Strongest keyword signal. \\ \addlinespace
\texttt{global\_subj} & Text subjectivity score [0,1]. & Subjective content provokes sharing. \\ \addlinespace
\texttt{self\_ref\_min} & Min. shares of referenced articles. & Floor of outlet audience. \\ \addlinespace
\texttt{LDA\_01} & Closeness to LDA topic 1. & Latent topic distribution. \\ \addlinespace
\texttt{non\_stop\_uniq} & Rate of unique non-stop words. & Lexical diversity. \\ \addlinespace
\texttt{kw\_avg\_min} & Mean of min. shares among keyword groups. & Lower bound of reach. \\ \addlinespace
\texttt{avg\_token\_len} & Mean word length (chars). & Correlates with reading difficulty. \\ \addlinespace
\texttt{LDA\_02} & Closeness to LDA topic 2. & Latent topic distribution. \\ \addlinespace
\texttt{LDA\_04} & Closeness to LDA topic 4. & Latent topic distribution. \\ \addlinespace
\texttt{n\_uniq\_tokens} & Rate of unique words / total words. & Vocabulary richness. \\ \addlinespace
\texttt{LDA\_03} & Closeness to LDA topic 3. & Latent topic distribution. \\ \addlinespace
\texttt{n\_tokens\_cont} & Total words in article. & Content length signal. \\ 
\bottomrule
\end{tabular}
\caption{Selected 15 UCI metadata features.}
\label{tab:single_col_features}
\end{table}

\subsection{Feature Selection Ablation}
\begin{figure}[h]
    \centering
    \includegraphics[scale=0.30]{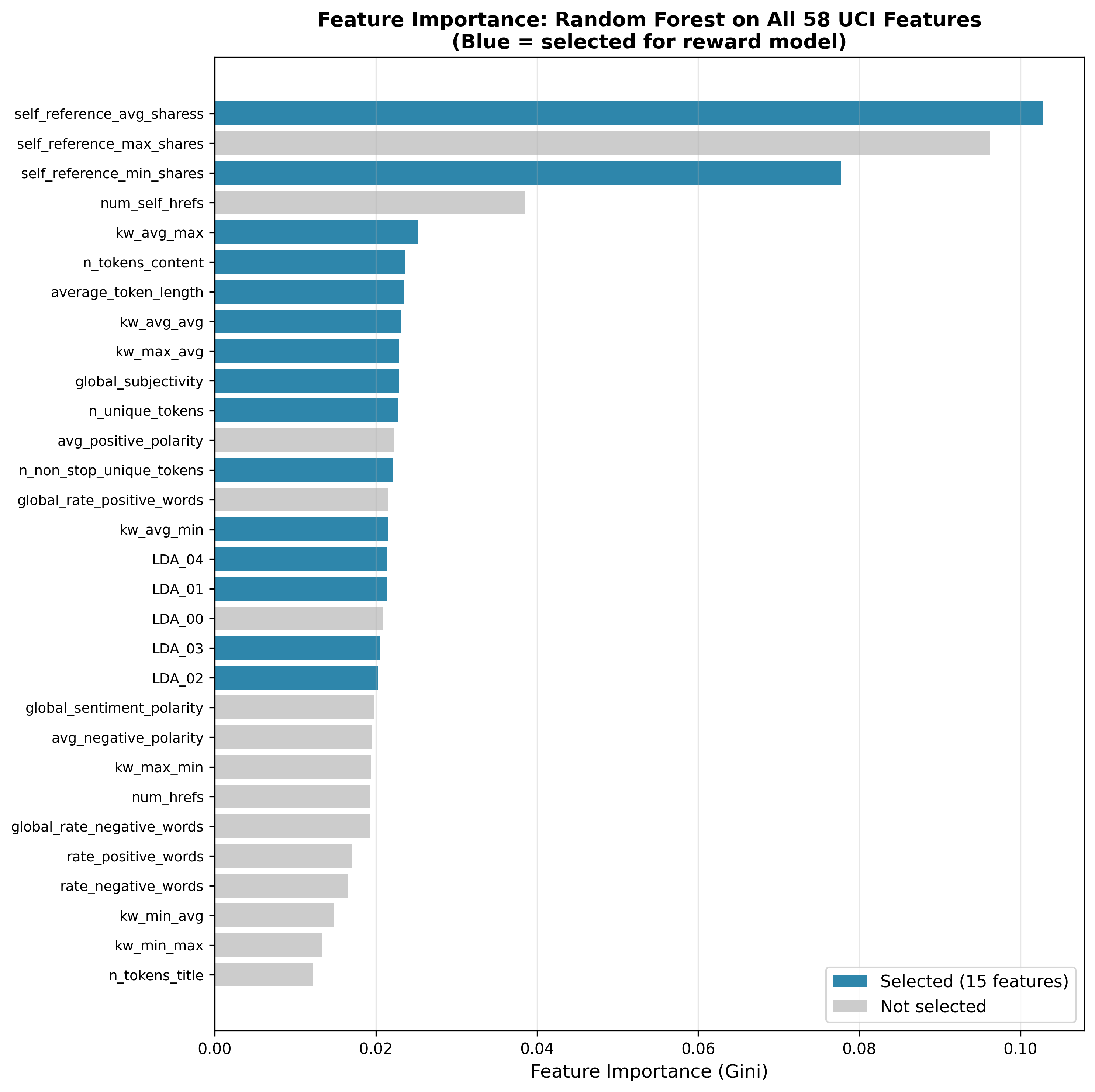}
    \caption{Gini feature importance ranking across UCI metadata features.}
    \label{fig:feature_importance}
\end{figure}

\begin{figure}[h]
    \centering
    \includegraphics[scale=0.30]{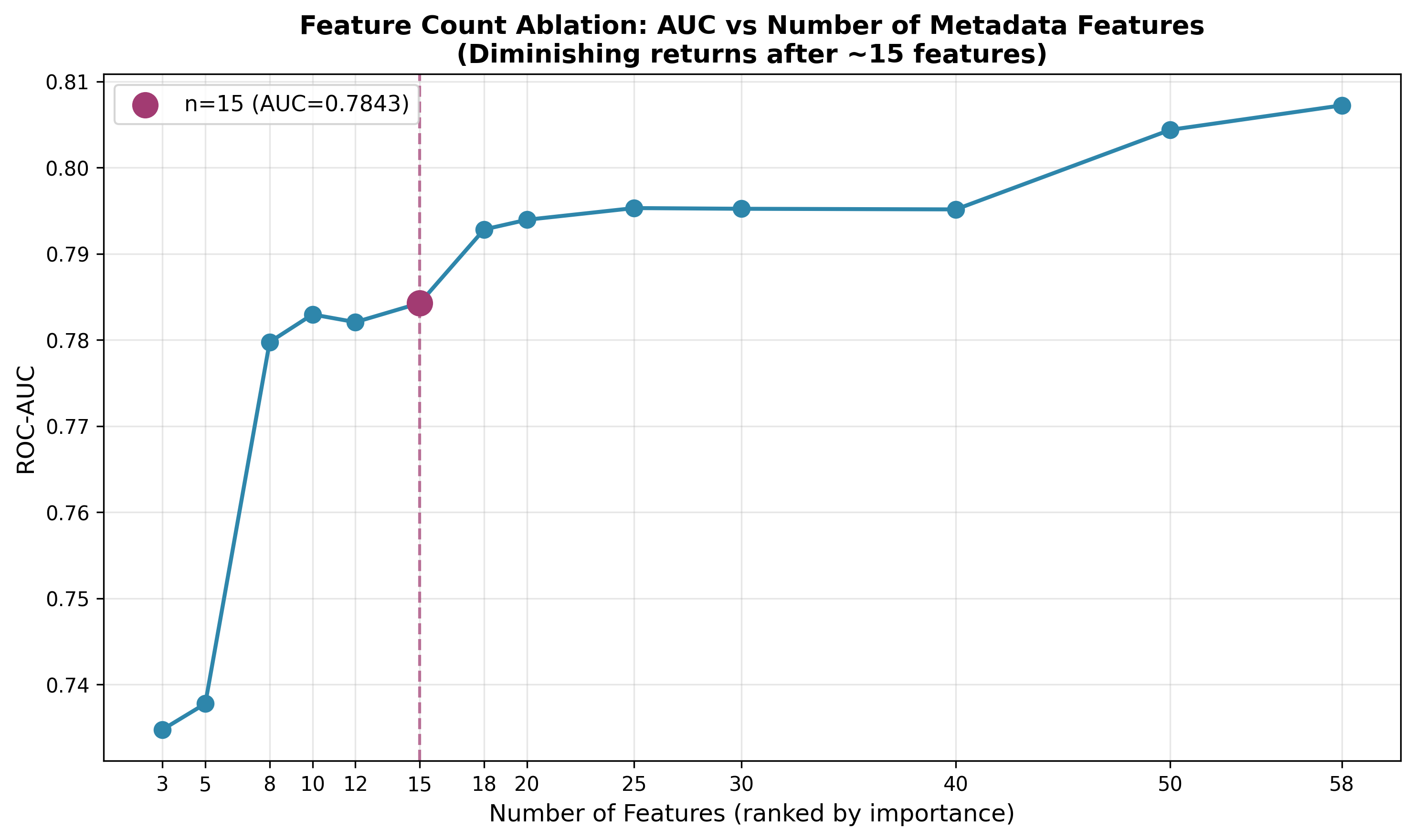}
    \caption{Feature count ablation (ROC-AUC vs. number of features).}
    \label{fig:auc_ablation}
\end{figure}

From 58 available UCI metrics, 15 actionable features were selected via Random Forest feature importance ranking (Figure \ref{fig:feature_importance}) and an actionability filter excluding immutable channel/timing metadata. An ablation over feature count (Figure \ref{fig:auc_ablation}) confirms diminishing marginal returns beyond $n=15$ features (AUC transitions from $0.735$ at $n=3$ to $0.784$ at $n=15$, gaining only $0.023$ across the remaining 43 non-actionable dimensions).

\section{Marketing Email Data and Model} 
\label{sec:email-features}

\subsection{Dataset}
\label{subsubsec:dataset_target_label}

Our second experiment is focused on marketing email hyper-personalization. We used a proprietary dataset of historical user interactions (click-throughs) with marketing emails. To isolate true engagement driven by content rather than external factors (such as subject line appeal), the dataset was constrained to emails that were successfully opened by the recipient.

The primary optimization objective---and the target label for our objective function---is a binary classification task: whether the user clicked a link within the email (\textit{clicked} = 1) or did not (\textit{clicked} = 0). Because email click-through rates are inherently skewed toward the negative class, addressing severe class imbalance was a central consideration in both the data preparation and objective function design.

\subsection{Feature Engineering}
\label{subsubsec:feature_engineering}

Similar to the first experiment, to capture the complex interplay between the email content and the recipient's profile, the model ingests two distinct feature sets: unstructured text and structured tabular metadata.

\paragraph{Text Representation:} The raw body of the email was mapped into a continuous vector space using a pre-trained SentenceTransformer \texttt{all-mpnet-base-v2} \cite{reimers-2019-sentence-bert, song2020mpnet}. This generated dense, 768-dimensional semantic embeddings capable of capturing the stylistic and thematic nuances of the text.
    
\paragraph{Tabular Data Transformation:} The proprietary numerical metadata required specialized imputation and scaling to handle missingness and varied statistical distributions. We utilized a bifurcated preprocessing pipeline via a \texttt{ColumnTransformer}. All tabular features were standardized using a standard scaler (zero mean, unit variance) to ensure stable gradient flow during network training.
\paragraph{}
The proprietary marketing dataset contains hundreds of candidate features spanning demographic profiles, real-time transaction histories, and historical communication engagement. To construct the reward model's tabular input ($D_{tab}$), we select 28 specific features through a filtering process optimized for our early-concatenation neural architecture. Due to confidentiality requirements, more details on the features and feature selection cannot be provided here. The 28 selected features provide the neural network with the exact behavioral priors necessary to evaluate how a specific user profile will react to the $768$-dimensional text embedding.

\subsection{Objective Function Architecture and Training}
\label{subsubsec:email_objective_function}

Similar to the first experiment, we train a shallow MLP as the differentiable objective function $R(x, z)$, where $x \in \mathbb{R}^{768}$ is the email text embedding and $z \in \mathbb{R}^{28}$ is the preprocessed, fixed tabular user persona vector. The modalities are fused via early concatenation:

\begin{equation}
\begin{aligned}
    \mathbf{v} &= [\mathbf{x} \parallel \mathbf{z}] \in \mathbb{R}^{796} \\
    \mathbf{h}_1 &= \text{Dropout}_{0.3}(\text{ReLU}(\text{BN}(\mathbf{W}_1 \mathbf{v} + \mathbf{b}_1))) \\
    \mathbf{h}_2 &= \text{Dropout}_{0.3}(\text{ReLU}(\text{BN}(\mathbf{W}_2 \mathbf{h}_1 + \mathbf{b}_2))) \\
    \hat{p} &= \sigma(\mathbf{W}_3 \mathbf{h}_2 + \mathbf{b}_3)
    \label{eq:mlp_architecture}
\end{aligned}
\end{equation}

where $\mathbf{W}_1 \in \mathbb{R}^{256 \times 796}$, $\mathbf{W}_2 \in \mathbb{R}^{64 \times 256}$, and $\mathbf{W}_3 \in \mathbb{R}^{1 \times 64}$ denote the learnable weight matrices, and $\hat{p} \in (0, 1)$ represents the predicted probability that the user engages with a link within the opened email. And to address the heavily imbalanced click data, the network is trained using Binary Cross-Entropy with Logits Loss ($\mathcal{L}_{BCE}$), scaled by a dynamic positive weight multiplier ($w_p = \frac{N_{\text{negative}}}{N_{\text{positive}}}$). Training utilizes the AdamW optimizer ($lr = 10^{-3}$, weight decay $= 10^{-4}$) with a batch size of $256$ for $15$ epochs. Model checkpointing is tied directly to the validation PR-AUC to preserve the highest sensitivity to the rare positive class.

\begin{figure}[h]
    \centering
    \includegraphics[scale=0.28]{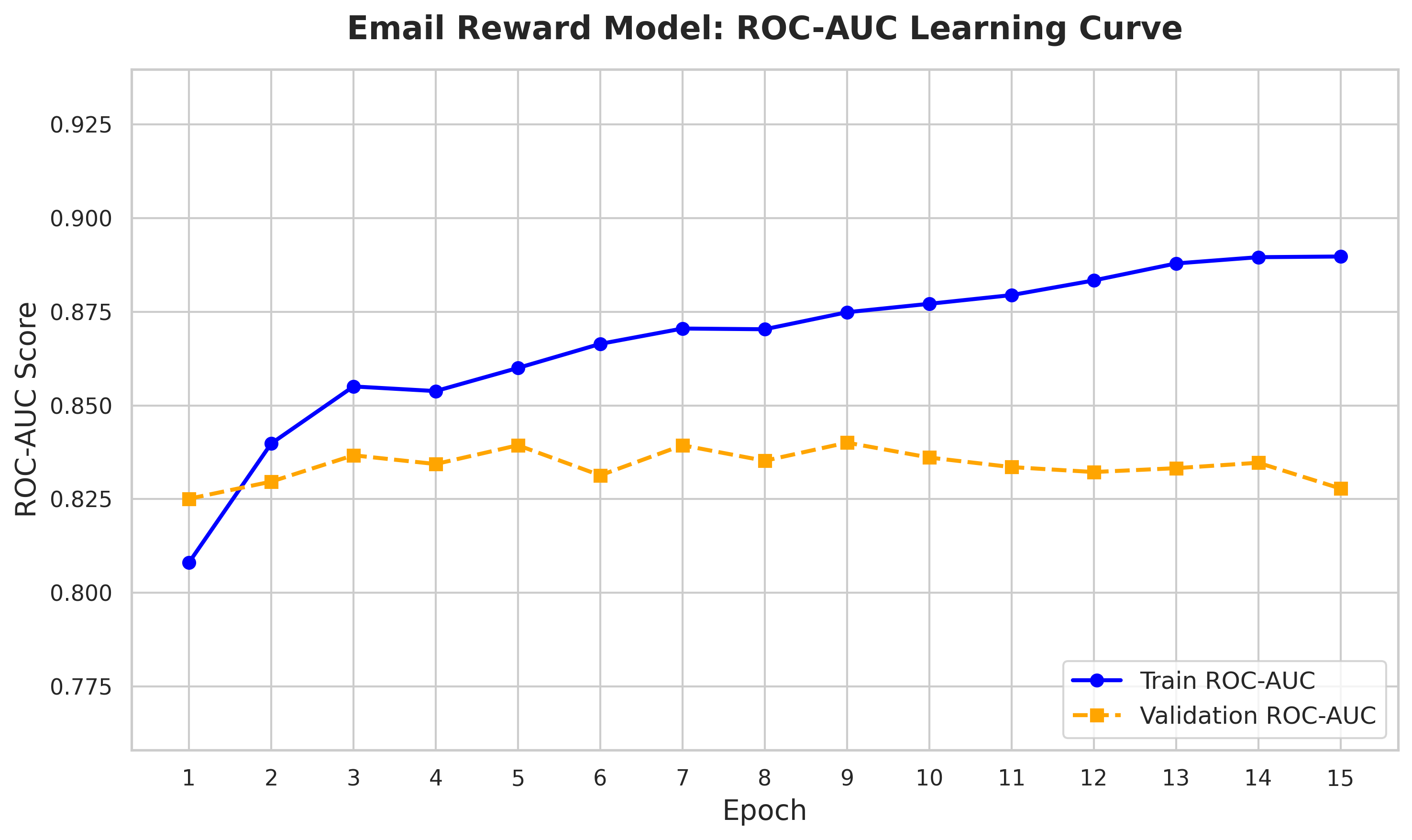}
    \caption{Epoch-by-epoch ROC-AUC learning curve for the Marketing Email Objective Function.}
    \label{fig:roc_curve}
\end{figure}

As illustrated in Figure \ref{fig:roc_curve}, the model demonstrated strong and rapid convergence. The optimal weights were captured at Epoch 5. When strictly evaluated on the unseen test dataset, this optimal checkpoint achieved a final ROC-AUC of 0.8394 and a PR-AUC of 0.0917, representing a $>4.5\times$ relative lift over the random prevalence baseline ($\pi \approx 0.02$) under extreme positive-class sparsity.

\section{Evaluation Metrics}
\label{sec:appendix_eval_metrics}
Evaluation metrics for OOCO performance are presented in Table~\ref{tab:metrics}.

\begin{table*}[t]
\centering
\small
\setlength{\tabcolsep}{6pt}

\begin{tabular}{@{} p{0.15\textwidth} p{0.15\textwidth} p{0.56\textwidth} c @{}}
\toprule
\textbf{Category} & \textbf{Metric} & \textbf{Description} & \textbf{Goal} \\
\midrule
\multirow{2}{*}{\textbf{Reward Opt.}} & Mean Imp. (\%) & Average relative increase in scalar reward $\hat{R}_{\phi}$ across the corpus. & Maximize \\
 & Improved (\%) & Proportion of rewritten texts where $\hat{R}_{\phi}(x^*) > \hat{R}_{\phi}(x_0)$. & Maximize \\
\midrule
\multirow{4}{*}{\textbf{Constraints}} & Semantic BES & Bidirectional entailment score to ensure semantic fidelity and prevent hallucination. & Maximize \\
 & Length Ratio & Symmetric ratio $\min(|x^*|/|x_0|, |x_0|/|x^*|)$ to ensure structural adherence. & $\approx 1.0$ \\
 & Perplexity & Cross-entropy of the text under a reference LM to assess linguistic fluency. & Minimize \\
 & Coherence & Mean cosine similarity between adjacent sentence embeddings for logical flow. & Maximize \\
\bottomrule
\end{tabular}
\caption{Evaluation metrics for OOCO performance. The metrics are divided into reward-driven gains (Optimization) and quality-preservation standards (Constraints).}
\label{tab:metrics}
\end{table*}

\section{Constraint Satisfaction Metrics} 
\label{sec:metrics}

To audit sequence optimizations against degenerate solutions and reward hacking, we evaluate four formal constraint metrics.

\subsection{Bidirectional Entailment Score (BES)}
Measures semantic equivalence via NLI model $M_{\text{NLI}}$ to penalize information omission and hallucination:
\begin{equation}
\begin{aligned}
E_{\text{fwd}} &= M_{\text{NLI}}(X, Y), \quad E_{\text{bwd}} = M_{\text{NLI}}(Y, X) \\
\text{BES}(X, Y) &= \frac{2 \cdot E_{\text{fwd}} \cdot E_{\text{bwd}}}{E_{\text{fwd}} + E_{\text{bwd}}} \in [0, 1]
\end{aligned}
\end{equation}
For long sequences, sentence-aligned chunking uses $E_{\text{fwd}} = \frac{1}{n} \sum_{i=1}^{n} \max_j M_{\text{NLI}}(x_i, y_j)$.

\subsection{Length Ratio}
Enforces structural length invariance $L_r \in (0, 1]$:
\begin{equation}
L_r(X,Y) = \min\left(\frac{|Y|}{|X|}, \frac{|X|}{|Y|}\right)
\end{equation}

\subsection{Perplexity / Cross-Entropy (PPL)}
Evaluates natural language fluency via average token cross-entropy (negative log-likelihood) under a reference language model $M_{\text{ref}}$:
\begin{equation}
\text{PPL}(Y) = -\frac{1}{T}\sum_{t=1}^{T} \log P_{M_{\text{ref}}}(y_t \mid y_{<t})
\end{equation}
Lower values indicate higher fluency and lower cross-entropy under the reference distribution.

\subsection{Coherence}
Measures local semantic continuity via adjacent sentence embedding cosine similarity:
\begin{equation}
\text{Coh}(Y) = \frac{1}{n-1} \sum_{i=1}^{n-1} \cos(\phi(s_i), \phi(s_{i+1})) \in [0, 1]
\end{equation}

\section{A Rewriting Example}
\label{sec:example}

Table \ref{tab:rewrite-trace-3789} illustrates an iterative optimization trace on the Mashable virality task.

\begin{table*}[htbp]
\centering
\footnotesize
\setlength{\tabcolsep}{4pt}
\renewcommand{\arraystretch}{1.5}
\begin{tabular}{c c c p{0.21\textwidth} p{0.49\textwidth}}
\toprule
\textbf{Iter.} & \textbf{Score} & \textbf{$\Delta$Score} & \raggedright\textbf{Rewriting Strategies} & \textbf{Rewritten Text} \\
\midrule
1 & 0.4505 & --- & \textit{(original, no rewrite)} & LAS VEGAS --- At a private press event Sunday evening, Toshiba gave us a first look at its upcoming line of Ultra HD 4K TVs. The L9300 series is headlined by an 84-inch model (pictured above), but also includes a 58 and 65-inch set... \\
\midrule
2 & 0.4630 & $+0.013$ & Visceral \textbar{} Esoteric \textbar{} Circular \textbar{} Concrete \textbar{} Radical & LAS VEGAS --- In the hushed glow of a private press gathering Sunday night, Toshiba peeled back the curtain on its next-generation Ultra HD 4K arsenal... \\
\midrule
\multicolumn{5}{c}{\textcolor{green!60!black}{\textit{$\cdots$\; iterations 3--20 omitted $\cdots$}}} \\
\midrule
21 & \textbf{0.6185} & \textbf{$+0.022$} & \textbf{Bold \textbar{} Lucid \textbar{} Dynamic \textbar{} Dense \textbar{} Traditional} & \textbf{In a hush-filled private press gathering Sunday night, Toshiba ripped the veil from its next-generation Ultra HD 4K arsenal, igniting the electric anticipation that only a true breakthrough can spark...} \\
\bottomrule
\end{tabular}
\caption{Optimization trajectory generated by GSM-Interpreter (GPT-120B) on Mashable News data.}
\label{tab:rewrite-trace-3789}
\end{table*}

\section{Computing Infrastructure and Budget}
\label{sec:compute}
Language models include Llama-3.3-70B-Instruct (70B) and GPT-OSS-120B (117B). Sentence embeddings use \texttt{all-mpnet-base-v2} (110M). MLP reward/interpreter models scale under 1M parameters. Computations were executed on NVIDIA A100-40GB GPUs ($\approx 60$ total GPU hours).

\end{document}